\documentclass[journal]{IEEEtran}
\usepackage{amsmath,amssymb,amsthm,bm}
\usepackage{graphicx}
\usepackage{booktabs}
\usepackage{microtype}
\usepackage{xcolor}
\usepackage[ruled,linesnumbered]{algorithm2e}
\usepackage{tikz}
\usetikzlibrary{arrows.meta,positioning,shapes.geometric,backgrounds,calc}
\definecolor{navy}{HTML}{175479}
\usepackage[colorlinks=true,allcolors=navy]{hyperref}
\hypersetup{pdftitle={False Certainty in Generative Image Compression: Rate-Distortion-Risk and Certified Deployment},pdfauthor={Nikolay I. Kalmykov and Anh-Huy Phan},
  pdfsubject={IEEE Signal Processing Letters, author-accepted manuscript, doi: 10.1109/LSP.2026.3765441},
  pdfkeywords={generative image compression, conformal prediction, uncertainty quantification}}
\makeatletter
\def\ps@accepted{%
  \def\@oddhead{\normalfont\footnotesize\raisebox{-3pt}[0pt][0pt]{%
   \parbox[b]{\textwidth}{\textsc{Author-accepted manuscript}\hfill
   \href{https://ieeexplore.ieee.org/document/11854386}{\textit{IEEE Signal Processing Letters}}%
   \enspace$\cdot$\enspace Early Access, 21 Dec. 2026\enspace$\cdot$\enspace
   \href{https://doi.org/10.1109/LSP.2026.3765441}{doi: 10.1109/LSP.2026.3765441}\hfill\thepage\par\vskip3pt\hrule height .35pt}}}%
  \let\@evenhead\@oddhead
  \def\@oddfoot{\normalfont\fontsize{7.5}{8.5}\selectfont\raisebox{-4pt}[0pt][0pt]{%
   \parbox[b]{\textwidth}{\hrule height .3pt\vskip 2.5pt
   \textcopyright{} 2026 IEEE. Personal use of this material is permitted. Permission from IEEE must be obtained for all other uses, in any current or future media, including reprinting/republishing this material for advertising or promotional purposes, creating new collective works, for resale or redistribution to servers or lists, or reuse of any copyrighted component of this work in other works.}}}%
  \let\@evenfoot\@oddfoot}
\makeatother

\newtheorem{theorem}{Theorem}
\newtheorem{proposition}{Proposition}
\newtheorem{definition}{Definition}

\newcommand{\Cod}{\mathsf{C}}
\newcommand{\enc}{\mathsf{E}}
\newcommand{\dec}{\mathsf{D}}
\newcommand{\quant}{\mathsf{Q}}
\newcommand{\dsem}{d_{\mathrm{s}}}

\begin{document}

\title{False Certainty in Generative Image Compression:\\ Rate-Distortion-Risk and Certified Deployment}

\author{\href{https://orcid.org/0009-0000-4069-9117}{Nikolay~I.~Kalmykov} and \href{https://orcid.org/0000-0002-5509-7773}{Anh-Huy~Phan}%
\thanks{This work was supported by the Russian Science Foundation under Grant 25-41-00091 and by the National Natural Science Foundation of China (NSFC) under Grant W2412085.}%
\thanks{\raggedright The authors are with the Skolkovo Institute of Science and Technology, Moscow 121205, Russia. Corresponding author: Nikolay I. Kalmykov (\href{mailto:nikolay.kalmykov@skoltech.ru}{nikolay.kalmykov@skoltech.ru}). Code and data: \href{https://github.com/nkalmykovsk/rate-distortion-risk}{\mbox{github.com/nkalmykovsk/rate-distortion-risk}}.}}

\IEEEaftertitletext{\vspace{-2\baselineskip}}
\setlength{\dbltextfloatsep}{9pt plus 2pt minus 2pt}
\setlength{\floatsep}{7pt plus 2pt minus 2pt}
\setlength{\textfloatsep}{9pt plus 2pt minus 2pt}
\maketitle
\thispagestyle{accepted}

\begin{abstract}
Deterministic generative image codecs produce a single reconstruction without indicating uncertainty. Benign source perturbations can cross quantization boundaries and yield semantically different, equally plausible reconstructions, revealing \emph{false certainty}. We quantify instability using an encoder-side orbit of $K$ re-encodings. Instability is heavy-tailed for every tested generative decoder. At the lowest generative rates, up to $97\%$ of images exceed the 95th-percentile spread of a fixed mean-squared-error reference at $0.164$ bits per pixel. Calibrating each of $M$ tiers at $\alpha$ yields about $2\alpha$ marginal harm in our experiments. Under exchangeability, conformal risk control at $\alpha/M$ per tier bounds the probability of a harmful generative shipment by $\alpha$. A $132$-byte error map localizes reconstruction errors for the receiver. In a pre-registered study at $0.0156$ bits per pixel, three raters judged $64\%$ of $400$ image pairs content-altered by majority. The routing score achieves an area under the receiver operating characteristic curve of at least $0.996$ for detecting the $10\%$ of images with the largest delivered DINOv2 feature error, and $0.52$ for panel-rated harm.
\end{abstract}


\section{Introduction}
\looseness=-1 \IEEEPARstart{L}{earned} generative codecs have detached perceptual quality from bitrate: one-step diffusion decoders reconstruct plausible images from as little as $0.004$ bits per pixel in real time~\cite{jia2026codlite,guo2025oscar,onedc2025,stablecodec2025}. A generative codec can fabricate the missing content, and its deterministic decoder presents exactly one confident answer. Viewers can attribute codec-induced changes to intentional editing~\cite{chi2026hallucinates}. Plausible reconstructions can alter symbols~\cite{hofer2024taxonomy} and impair iris recognition at high compression~\cite{bergmann2024trustworthy}.

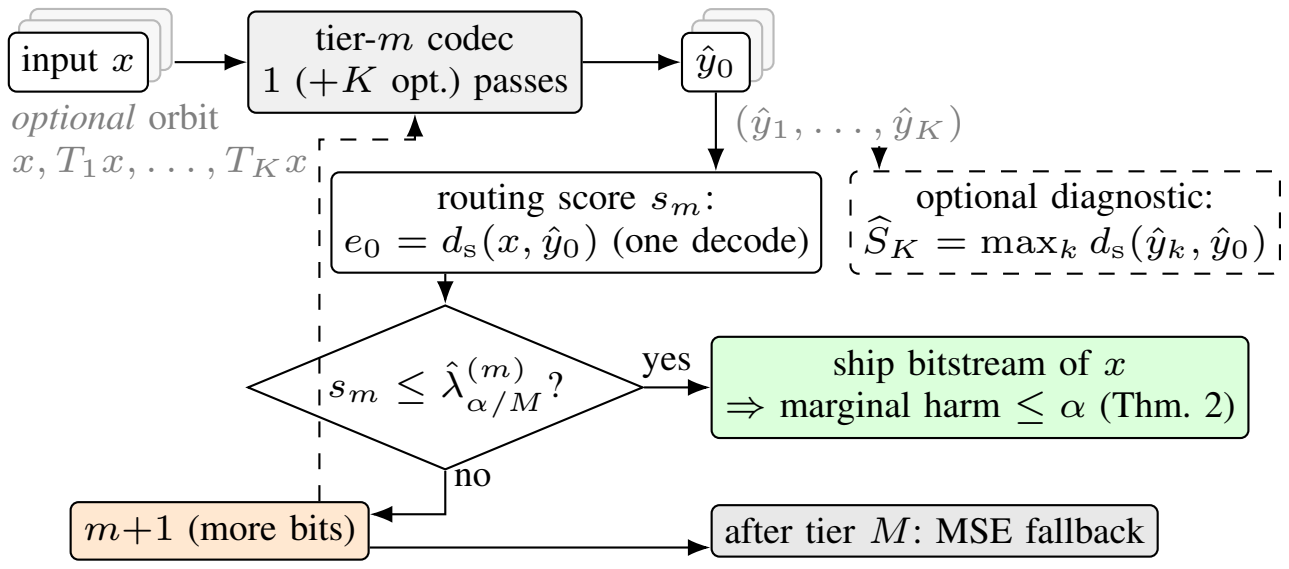
\begin{figure}[t]
\centering
\begin{tikzpicture}[font=\scriptsize, >={Latex[length=1.5mm]},
  box/.style={draw, rounded corners=1.5pt, inner sep=2.4pt, align=center, fill=white},
  op/.style={box, fill=gray!12},
  gh/.style={draw=gray!55, fill=gray!6, rounded corners=1.5pt}]
\node[box] (x) at (0,0) {input $x$};
\node[op, right=6.5mm of x] (cod) {tier-$m$ codec\\ $1$ ($+K$ opt.)\ passes};
\node[box, right=6.5mm of cod] (rec) {$\hat y_0$};
\begin{scope}[on background layer]
  \foreach \d in {1.5,0.75}{
    \draw[gh] ([shift={(\d mm,\d mm)}]x.south west) rectangle ([shift={(\d mm,\d mm)}]x.north east);
    \draw[gh] ([shift={(\d mm,\d mm)}]rec.south west) rectangle ([shift={(\d mm,\d mm)}]rec.north east);}
\end{scope}
\node[below=0.5mm of x.south west, anchor=north west, gray, align=left, inner sep=0.5pt]
  (orb) {\emph{optional} orbit\\ $x,T_1x,\dots,T_Kx$};
\node[below right=0.6mm and -1.4mm of rec.south east, anchor=north west, gray, inner sep=0.5pt]
  (recg) {$(\hat y_1,\dots,\hat y_K)$};
\draw[->] ([xshift=1.7mm]x.east) -- (cod);
\draw[->] (cod) -- (rec);
\node[box, inner sep=2.2pt, anchor=north west] (e0) at ($(cod.west |- cod.south)+(5.5mm,-3.8mm)$)
  {routing score $s_m$:\\ $e_0=\dsem(x,\hat y_0)$ (one decode)};
\node[box, inner sep=2.2pt, dashed, right=1.8mm of e0] (sk)
  {optional diagnostic:\\ $\widehat S_K=\max_k \dsem(\hat y_k,\hat y_0)$};
\draw[->] (rec.south) -- (rec.south |- e0.north);
\draw[->, dashed] ([xshift=2mm]recg.south) -- ([xshift=2mm]recg.south |- sk.north);
\node[draw, diamond, aspect=2.4, inner sep=0.4pt, anchor=north] (dec)
  at ($(e0.south west)+(7.6mm,-2.0mm)$) {$s_m\le\hat\lambda^{(m)}_{\alpha/M}$?};
\node[box, fill=green!14, anchor=west] (ship) at ($(dec.east)+(4.4mm,0)$)
  {ship bitstream of $x$\\ $\Rightarrow$ marginal harm $\le\alpha$ (Thm.~2)};
\draw[->] ([xshift=7.6mm]e0.south west) -- (dec.north);
\draw[->] (dec) -- node[above, inner sep=1.5pt, xshift=-0.7mm]{yes} (ship);
\node[box, fill=orange!18, anchor=north east] (esc) at ($(dec.south)+(-5mm,-2.0mm)$)
  {$m{+}1$ (more bits)};
\node[box, fill=gray!18, anchor=west] (fb) at (esc.east -| ship.west)
  {after tier $M$: MSE fallback};
\draw[->] (dec.south) |- node[pos=0.08, right, inner sep=1.5pt]{no} ([yshift=1.1mm]esc.east);
\draw[->] ([yshift=-1.1mm]esc.east) -- ([yshift=-1.1mm]fb.west);
\draw[->, dashed] ([xshift=6.6mm]esc.north) |- ($(cod.south)+(0,-1.7mm)$) -- (cod.south);
\end{tikzpicture}
\caption{Conformally certified routing with an optional orbit diagnostic. The sender's single-decode error drives a calibrated threshold; rejected images escalate the tier and finally fall back to a distortion-optimized codec; calibrating each tier at $\alpha/M$ bounds the marginal harm mass of generative shipments at $\alpha$ (Thm.~\ref{thm:tiered}, via Thm.~\ref{thm:crc}). $K$ optional re-encodings expose the hidden spread (Fig.~\ref{fig:strip}).}
\label{fig:scheme}
\end{figure}

\begin{figure*}[t]
\centering
\includegraphics[width=0.57\textwidth]{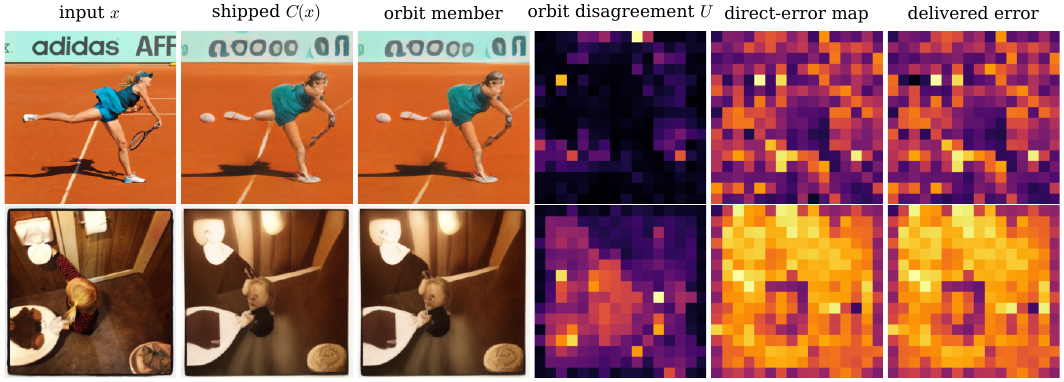}
\caption{Localizing delivered semantic changes at the $128$-byte entry tier. Two benign orbits at $0.0039$\,bpp (examples selected among high-instability images; all quantitative claims use all $867$, E6): visually identical inputs decode to different content (the ``adidas'' banner becomes different pseudo-glyphs per member). At $0.125$\,bpp the banner remains legible after input resampling. Right three columns show the $16{\times}16$ token maps of E6: orbit disagreement $U$ marks \emph{instability} (AUROC $0.64$--$0.75$); the sender's direct-error map localizes delivered errors at AUROC $0.99$, sharing the color scale of the target (rightmost). \protect\hyperlink{credits}{Credits.}}
\label{fig:strip}
\end{figure*}

This letter makes the failure mode quantitative, predictable, and controllable (Fig.~\ref{fig:scheme}; Alg.~\ref{alg:route}). Even in a deterministic generative codec $\Cod=\dec\circ\quant\circ\enc$, benign input perturbations can cross quantization-cell boundaries and yield semantically different reconstructions (Fig.~\ref{fig:strip}). The single confident output hides an entire orbit of alternatives: \emph{false certainty}, zero apparent uncertainty with large actual uncertainty.

\looseness=-1 \textbf{Contributions.}
(i)~We formalize false certainty through the \emph{semantic modulus of continuity} $\omega_{\Cod}$ of the encode--decode map. The measured orbit spread is heavy-tailed for the one-step diffusion and GAN codecs we test (Sections~\ref{sec:formal} and~\ref{sec:exp}).
(ii)~We probe $\omega_{\Cod}$ \emph{at the encoder} from $K$ re-encodings of a benign orbit (finite-sample quantile bound, Prop.~\ref{prop:orbit}). Orbit spread predicts sensitivity to a held-out source perturbation better than direct reconstruction error (E2). For the DINO-defined loss at $\alpha=0.05$, CoD-Lite routing averages $0.0170$\,bpp with direct error alone and $0.0202$\,bpp with orbit spread added (E3). A $132$-byte direct-error map localizes delivered errors (E6).
(iii)~We apply conformal risk control~\cite{angelopoulos2024crc} to encoder-side routing with any score (Thm.~\ref{thm:crc}). Under exchangeability, a union bound over $M$ tiers calibrated at $\alpha/M$ limits the probability of a harmful generative shipment to at most $\alpha$ (Thm.~\ref{thm:tiered}).
(iv)~Single-metric evaluation misleads twice: best-of-orbit gains inflate ${\sim}6\times$ (E5), and a pre-registered three-rater panel judges $64\,\%$ of delivered pairs content-altered vs.\ the threshold's $20\,\%$; the certificate, refit on the panel loss, holds, while $e_0$'s within-metric AUROC ${\ge}0.996$ collapses to $0.52$ (E7).
(v)~Bitstream-perturbation sensitivity separates codec families by two orders of magnitude and grows $28\times$ within the diffusion codec as rate falls (Sec.~\ref{sec:mech}), consistent with a decoder-side origin (causal identification left open).

\section{Related Work}
\looseness=-1 \textbf{Generative codecs.} GAN-based~\cite{mentzer2020hific,muckley2023msillm}, VQ-latent~\cite{jia2024glc}, and diffusion-based codecs~\cite{yang2023cdc,careil2024perco,vonderfecht2025diffc} trade pixel fidelity for realism; one-step distillation~\cite{jia2026codlite,guo2025oscar,onedc2025,stablecodec2025} makes them deployable. Light-field codecs exploit spatial and angular correlations for MSE-optimized coding~\cite{feng2025lfic}, reconstruct omitted views from transmitted views~\cite{liu2023multistream}, or jointly compress and enhance low-light inputs~\cite{liu2026probabilistic,liu2026coordinate}. The realism--fidelity tension is understood at the population level~\cite{blau2019rethinking,theis2024what}. ConHa predicts user preferences to adjust hallucination strength~\cite{aczel2024conha}. Forensic and user studies document how such changes affect image content and how viewers interpret them~\cite{chi2026hallucinates,hofer2024taxonomy}.

\textbf{Robustness of neural codecs.} Prior work is adversarial: crafted perturbations that destroy reconstructions or inflate rate~\cite{chen2023towards,kalmykov2026tmla,kovalev2024jpegai,nicrobustbench2025}. We study the complementary \emph{benign} regime and find instability without an attacker. Idempotence studies~\cite{kim2020instability,xu2024idempotence} analyze repeated \emph{codec application} and \cite{bitflip2026} perturbs the bitstream; our orbit perturbs the \emph{source}, once.

\looseness=-1 \textbf{Uncertainty and guarantees.} Test-time-augmentation ensembles approximate predictive uncertainty~\cite{ayhan2018tta,wang2019tta}; we transfer the mechanism to codecs, where deterministic decoding suppresses even sampling uncertainty. Conformal risk control (CRC) and Learn-Then-Test~\cite{angelopoulos2024crc,angelopoulos2022ltt} provide distribution-free guarantees. Prior work quantifies uncertainty in image restoration~\cite{angelopoulos2022im2im,belhasin2023puq}, controls distortion in symbol streams~\cite{occ2025}, and estimates uncertainty in learned video compression using deep ensembles~\cite{uqvideo2024}. Our contribution is a routing policy that applies CRC to a frozen image-codec ladder to control the risk of harmful generative shipments.

\section{False Certainty, Formally}
\label{sec:formal}
Let $\Cod = \dec \circ \quant \circ \enc$ be a deterministic codec and $\dsem$ a semantic dissimilarity on images (we instantiate $\dsem$ with DINOv2 cosine distance~\cite{oquab2024dinov2}, cross-checked against an independent embedding space and OCR agreement in Sec.~\ref{sec:exp}). Let $\mathcal{T}_\varepsilon$ be a set of \emph{benign} transforms with budget $\sup_{T}\dsem(Tx,x)\le\varepsilon$: sensor noise, re-saves, exposure jitter, sub-pixel framing.

\begin{definition}[Semantic modulus and amplification]
\label{def:modulus}
$\omega_{\Cod}(x;\varepsilon) \;=\; \sup_{T\in\mathcal{T}_\varepsilon} \dsem\!\big(\Cod(Tx),\,\Cod(x)\big)$, and the amplification $A_{\Cod}(x;\varepsilon)=\omega_{\Cod}(x;\varepsilon)/\varepsilon$.
\end{definition}

If $\Cod$ is $1$-Lipschitz in $\dsem$, then $A\le 1$. For a generative codec at low rate, $\quant$ can collapse $\mathcal{T}_\varepsilon$-orbits onto few tokens whose boundaries the orbit straddles, and $\dec$ can map adjacent cells to distinct plausible contents, so $A(x)$ can be large on a content-dependent subset: the heavy tail we measure in Sec.~\ref{sec:exp}.

\textbf{Encoder-side estimation.} The sender computes the optional orbit with $K$ extra encode--decode passes. Draw $T_1,\dots,T_K \sim \mu$ i.i.d.\ from a distribution on $\mathcal{T}_\varepsilon$ and form the \emph{orbit statistic}
\begin{equation}
\label{eq:orbit}
\widehat{S}_K(x) \;=\; \max_{1\le k\le K} \dsem\!\big(\Cod(T_k x),\,\Cod(x)\big).
\end{equation}

\begin{proposition}[Orbit quantile bound]
\label{prop:orbit}
Let $q_{1-\delta}(x)$ be the $(1{-}\delta)$-quantile of $\dsem(\Cod(Tx),\Cod(x))$ under $T\sim\mu$. Then
$\Pr\big[\widehat{S}_K(x) < q_{1-\delta}(x)\big] \le (1-\delta)^K$.
\end{proposition}
The \hyperlink{proofs}{Supplementary Material} gives the proof. For six i.i.d.\ draws and $\delta=0.25$, the bound is $0.75^6\approx0.18$. The experiments use six prescribed perturbations.

\section{Certified Routing: the Risk Axis}
\label{sec:risk}
\looseness=-1 At tier $m$, $\Cod_m(x)$ denotes the reconstruction of $x$. Its delivered DINO loss is $\ell_m(x)=\mathbf{1}\{\dsem(x,P(\Cod_m(x)))>\tau\}$, where $P$ models post-decoding processing (primary $P$: JPEG-90 re-save; four further pipelines in E3). For a fixed tier we omit $m$. Fix a real-valued encoder score $s$ before calibration. By default, $s(x)=e_0(x)=\dsem(x,\Cod(x))$ (one decode). The policy ships the bitstream of $x$ iff $s(x)\le\lambda$.

\begin{theorem}[Distribution-free risk control]
\label{thm:crc}
Let $(X_1,\dots,X_n,X_{n+1})$ be exchangeable. Fix $s$ and the loss $\ell:\mathcal X\to[0,1]$ independently of these observations. Let
$L_i(\lambda) = \ell(X_i)\,\mathbf{1}\{s(X_i)\le\lambda\}$,
which is non-decreasing in $\lambda$ and bounded by $1$; write $S_n=\{s(X_i)\}_{i=1}^{n}$. Choose
\begin{equation}
\label{eq:lambdahat}
\hat\lambda = \max\big\{\lambda\in S_n\cup\{-\infty\}:\ \tfrac{\sum_{i=1}^{n} L_i(\lambda)+1}{n+1} \le \alpha \big\}.
\end{equation}
With $\max\varnothing=-\infty$ (reject at this tier), the deployed policy satisfies
$\mathbb{E}\big[L_{n+1}(\hat\lambda)\big] \;\le\; \alpha$.
\end{theorem}

With several tiers, the sender tries each in order of increasing bitrate. An image reaches a later tier only if earlier tiers rejected it. Giving every tier the full budget $\alpha$ led to risks as high as $2.3\alpha$ in E3. We therefore divide the budget across tiers.

\begin{theorem}[Tiered routing with an $\alpha$-budget]
\label{thm:tiered}
Assume the conditions of Theorem~\ref{thm:crc} at each tier. Let tiers $1,\dots,M$ (increasing rate) have scores $s_m$ and shipped-loss families $L^{(m)}_i(\lambda)=\ell_m(X_i)\mathbf{1}\{s_m(X_i)\le\lambda\}$, each calibrated by \eqref{eq:lambdahat} at level $\alpha/M$; ship at the first accepting tier, else fall back. The expected loss from generative shipments satisfies
$\sum_{m=1}^{M}\mathbb{E}\big[\ell_m(X)\,\mathbf{1}\{\text{ship at }m\}\big]\le\alpha$.
\end{theorem}

The \hyperlink{proofs}{Supplementary Material} gives both proofs.

\emph{Remark.} For binary loss, Theorem~\ref{thm:tiered} bounds the probability that a generative tier ships a harmful reconstruction. At $\alpha=0.05$, this means at most five harmful generative shipments per 100 incoming images in expectation. Conditional risk uses only generative shipments as its denominator. E3 reports both rates for a single tier and separately certifies conditional risk using Learn-Then-Test~\cite{angelopoulos2022ltt} on a threshold grid fixed before calibration.

If all tiers reject, the MSE codec delivers the image. Harm on this path adds to the generative risk. E3 reports the combined risk and tests the policy under changes in post-processing.

On a fixed ladder with mandatory delivery, lowering delivered risk from the cheapest tier's $p_0$ to $\alpha<p_0$ requires at least $\Delta(p_0-\alpha)$ extra bpp on average if every alternative (including fallback) adds at least $\Delta>0$ bpp per image.

Alg.~\ref{alg:route} fixes $\tau$ and scaling on design data and calibrates thresholds by~\eqref{eq:lambdahat}. On Kodak-24 (H100, $\alpha{=}0.05$), routing added 48\,ms/image (CoD-Lite) and 151\,ms/image (StableCodec) over one encode at the selected tier. The optional $K{=}6$ orbit added a further 222 and 1111\,ms/image, respectively.

\begin{algorithm}[t]
\caption{Conformally certified tiered deployment}
\label{alg:route}
\footnotesize
\KwIn{image $x$; codec tiers $\Cod_1,\dots,\Cod_M$ (increasing rate); risk level $\alpha$; calibration set $\mathcal{D}$; \emph{optional:} benign set $\mathcal{T}$, orbit size $K$}
\textbf{calibrate (once):} for each tier $m$: compute $\{(s_m(x_i),\ell_m(x_i))\}_{x_i\in\mathcal{D}}$, set $\hat\lambda^{(m)}$ by \eqref{eq:lambdahat} at level $\alpha/M$\;
\For(\tcp*[f]{deployment, per image}){$m=1,\dots,M$}{
  $\hat y_0 \gets \Cod_m(x)$;\quad $s_m(x) \gets \dsem(x,\hat y_0)$\tcp*{one decode}
  \If{$s_m(x) \le \hat\lambda^{(m)}$}{
     transmit the tier-$m$ bitstream of $x$, optionally with the $4$-bit map of per-patch $\dsem(x,\hat y_0)$\;
     \emph{optional diagnostic:} $\widehat S_K \gets \max_k \dsem(\Cod_m(T_kx), \hat y_0)$, $T_k\sim\mu$ (audit, localization)\;
     \Return \tcp*{marginal harm $\le\alpha$ by Thm.~\ref{thm:tiered}}
  }
}
transmit the MSE-codec bitstream\tcp*{fallback}
\end{algorithm}

\begin{figure}[t]
\centering
\includegraphics[width=0.86\columnwidth]{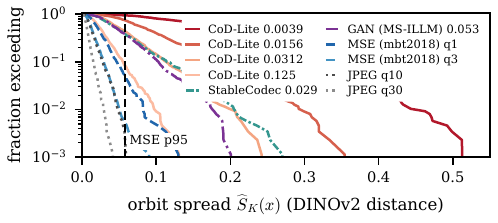}
\caption{False certainty is heavy-tailed. Complementary CDF of the orbit spread $\widehat{S}_K$ per codec; vertical line: 95th percentile of the MSE codec (mbt2018 q1, $0.164$\,bpp).}
\label{fig:tails}
\end{figure}
\begin{figure}[t]
\centering
\includegraphics[width=0.86\columnwidth]{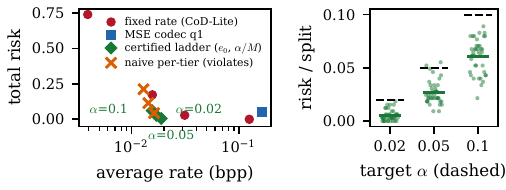}
\caption{The certified rate--risk ladder ($e_0$ score, leakage-free splits). Circles use one CoD-Lite rate for all images ($2.84\%$ risk at $0.03125$\,bpp) and diamonds show adaptive routing; naive per-tier calibration (crosses) violates every target. Right: \emph{empirical} fallback-inclusive delivered risk per repetition ($40$ splits, dots); the \emph{means} (bars) stay within $\alpha$ (exceedances: E3); Thm.~\ref{thm:tiered} certifies the generative marginal component.}
\label{fig:raterisk}
\end{figure}
\section{Mechanism Evidence: Bitstream Sensitivity (E4)}
\label{sec:mech}
Write $z=\quant(\enc(x))$ and $z'=\quant(\enc(Tx))$ for the codes of the original and perturbed images. With normalized Hamming distance $H(z,z')$,
\begin{equation}
\label{eq:decomp}
\dsem\big(\Cod(Tx),\Cod(x)\big) \;\le\; L_{\dec}\cdot H(z,z'),
\end{equation}
with $L_{\dec}:=\sup_{z\ne z'}\dsem(\dec(z'),\dec(z))/H(z,z')$ the decoder's Lipschitz constant in Hamming distance,
separating an \emph{encoder factor} from a \emph{decoder factor}. We report $\widehat{L}_{\dec}=\dsem/H$. CoD-Lite exposes raw tokens while MSE/JPEG streams are entropy-coded, so $H$ depends on the representation. Across CoD-Lite's tiers, sensitivity grows $28\times$ as the rate drops from $0.125$ to $0.0039$\,bpp. For MSE at $q=1$, the streams differ in about half their bits, yet their reconstructions remain close in DINO space (median \mbox{$\widehat{L}_{\dec}\!\approx\!0.009$}). The CoD-Lite trend is consistent with a decoder-side origin and motivates training or certifying the decoder for stability.

\section{Experiments}
\label{sec:exp}
\looseness=-1 \textbf{Protocol.} $867$ images (Kodak $24$, DIV2K $500$, COCO-val $343$, all $512^2$ center-fit), thirteen primary configurations (three learned-codec families plus JPEG controls): one-step diffusion CoD-Lite~\cite{jia2026codlite} at $\{0.0039, 0.0156, 0.0312, 0.125\}$\,bpp and StableCodec~\cite{stablecodec2025} (SD-Turbo distillation) at $\{0.0078, 0.0134, 0.0203, 0.029\}$\,bpp ($0.029$ for the orbit-spread comparison in E1), the GAN codec MS-ILLM~\cite{muckley2023msillm} at its lowest-rate configuration (measured $0.053$\,bpp), MSE-optimized mbt2018-mean~\cite{minnen2018joint} at $q\in\{1,3\}$, and JPEG at $q\in\{10,30\}$. Benign orbit: $K{=}6$ transforms (Gaussian noise $1/255$, JPEG-95 resave, $\pm1\%$ exposure (two), 1-pixel shift, a $512{\to}507{\to}512$ re-scale); the ``received condition'' models the platform re-processing the \emph{delivered} reconstruction: five post-decoding pipelines (JPEG-90 primary; JPEG-70, resize-$0.75$, WebP-80, resize$+$JPEG double in E3), none shown to the orbit. Semantic distance: DINOv2 cosine; $\tau$ is fitted on the design split as the 95th percentile of the MSE codec's received-condition error (${\approx}0.28$): the loss is thus anchored to the baseline's own error distribution, a circularity E7 tests against human judgment. E6 uses the five aligned members. Across all $13$ configurations, repeated encodes produced bit-exact streams in $11{,}271/11{,}271$ cases; for StableCodec, decoded pixels were additionally compared: $3{,}467/3{,}468$ pairs identical (the exception differs by one $8$-bit level).

\looseness=-1 \textbf{E1: False certainty is real and heavy-tailed} (Fig.~\ref{fig:tails}). At $0.0039/0.0156/0.0312$\,bpp, $96.5/75.0/43.8\,\%$ of CoD-Lite images exceed the fixed MSE reference's 95th-percentile orbit spread; the tail fraction falls monotonically to $8.4\,\%$ at $0.125$\,bpp, while at $0.0039$\,bpp the median is $8.4\times$ the MSE median. Near $0.031$\,bpp, 95th-percentile spread reaches $0.139$ for CoD-Lite and $0.349$ for MSE-trained DPICT~\cite{lee2022dpict}. The effect is neither diffusion- nor implementation-specific: the GAN codec at comparable rate behaves alike ($38.6\,\%$, $2.2\times$ the MSE median spread), and the architecturally distinct StableCodec shows a qualitatively similar heavy tail at the adjacent rate ($38.2\,\%$, $2.2\times$), though significantly below CoD-Lite's $43.8\,\%$ (McNemar $p{=}10^{-4}$), while the MSE control sits at $5.1\,\%$ and JPEG below $0.3\,\%$. Under the post-decoding received condition the delivered tail tracks the base error ($74.2\,\%$ at $0.0039$\,bpp above the MSE 95th percentile); under a held-out \emph{source} perturbation before re-encoding (transcoding), the source-fragility tail is $99.0\,\%$ against the matching MSE-fragility p95. On the $12$ text-bearing images (held-out JPEG-90 before encoding), median OCR string dissimilarity ($1-\text{\texttt{SequenceMatcher.ratio()}}$) was $1.0$ for CoD-Lite at $\le 0.0312$\,bpp and $0.94$ for the MSE codec. Lettering varied across CoD-Lite orbit members (Fig.~\ref{fig:strip}) but degraded consistently with MSE.

\begingroup\clubpenalty=10000 \textbf{E2: Predicting delivered error and sensitivity to source perturbations.} The \emph{delivered total error} $r(x)=\dsem(x,P(\Cod(x)))$ is well ranked by $e_0$ (top-decile AUROC $\ge 0.996$ on all ten configurations with received-condition measurements). Both compare the reconstruction with the source in DINO space, before ($e_0$) and after ($r$) a JPEG-90 re-save (Spearman $\rho{>}0.99$). \emph{Source-perturbation fragility} measures how far the reconstruction moves when the \emph{source} undergoes a held-out JPEG-90 re-save $T'$, $\dsem(\Cod(x),\Cod(T'x))$. Orbit spread $\widehat{S}_K$ identifies the most fragile $10\%$ of images with AUROC $0.85$--$0.93$ across CoD-Lite rates ($0.930$~vs.\ $0.905$ for $e_0$ on CoD-Lite at $0.125$\,bpp, $0.92$ on StableCodec at $0.029$\,bpp), ahead of $e_0$ at each tested generative tier. At the lowest CoD-Lite rate, the median DINO change was $0.002$ for a JPEG-90 re-save of the decoded image and $0.067$ for the same re-save of the source. For \emph{total} risk $e_0$ alone routes better (E3): the orbit's role is diagnosis and localization, not selection. Three members gave similar AUROC to six at the two CoD-Lite rates tested. Omitting JPEG-95 changed AUROC by less than $0.002$ at all four rates.

\endgroup
\looseness=-1 \textbf{E3: The risk axis is controllable with the decode the sender already has} (Fig.~\ref{fig:raterisk}). Disjoint design/calibration/test splits ($216/325/326$; $\tau$ and scaling fitted on design only; $40$ overlapping re-splits: means and split ranges, not CIs). \emph{Single tier} ($0.0039$\,bpp, $e_0$): marginal harm $0.015/0.049/0.100$ at $\alpha=0.02/0.05/0.10$ while shipping $28/31/36\,\%$; conditional-on-shipping risk is $6/16/28\,\%$ (Remark). Conditional certification via LTT ($\alpha_c{=}0.10$, $\delta{=}0.10$, design-fixed grid) \emph{succeeds}: nonempty in $37/40$ splits, shipping $26.4\,\%$ (over nonempty splits) at conditional risk $0.028$. \emph{Tiered ladder} (four rates, MSE fallback): naive per-tier calibration violates every target ($0.043/0.114/0.212 = 2.1$--$2.3\times\alpha$); the $\alpha/M$ budget restores control (fallback-inclusive delivered risk $0.005/0.027/0.061$, exceeding $\alpha$ in $0/2/0$ of $40$ splits) at $0.0189/0.0170/0.0155$\,bpp. On average, the $\alpha{=}0.02$ policy strictly dominates the $0.0312$-bpp tier. At $\alpha{=}0.05$, routing used $45.5\%$ fewer payload bits than fixed CoD-Lite at $0.03125$\,bpp (mean delivered DINO risk $2.68\%$ vs.\ $2.84\%$). Permuting CoD-Lite tiers within each split raised risk to $29.88\%$ at identical byte counts ($0.0170$\,bpp on average), with MSE fallback assignments fixed. Thus, assigning rates by image avoided about 27 DINO-defined harms per 100 deliveries at the same payload. For mbt2018-mean $q{=}1$ ($0.164$\,bpp, $5.3\%$ risk), the MSE-to-routed rate ratio averages $9.7$ over splits. 

\looseness=-1 \emph{Pipeline shift.} After JPEG-90 calibration, mean delivered risk stayed within $\alpha$ on JPEG-70, resize-$0.75$, and double re-save. WebP-80 exceeded targets $0.02/0.05$ ($0.024/0.052$). Refitting $\tau$ and routing thresholds gave $0.008/0.030/0.064$. The protocol replicates on StableCodec's four-rate ladder: naive again violates every target ($2.2/2.1/1.9\times\alpha$); the $\alpha/M$ budget certifies $0.004/0.029/0.060\le\alpha$ (fallback-inclusive $0.007/0.031/0.061$; above $\alpha$ in $1/40$ splits per level), and the $0.029$-bpp tier stays below $\alpha$ on all four alternate pipelines.

\begingroup\clubpenalty=10000 \textbf{E5: Best-of-orbit shipping, a single-metric caution.} On the CoD-Lite tiers, shipping the orbit member closest to $x$ in DINO space is free once the orbit exists; the default is best for only $7$--$10\,\%$ of images, yet the $13$--$19\,\%$ DINO gains shrink to $+3.4/+2.9/+1.6\,\%$ in CLIP~\cite{radford2021clip} at the three lowest rates (Wilcoxon $p<0.006$). At the highest rate CLIP shows no gain. LPIPS~\cite{zhang2018lpips} (one tier) and PSNR show no consistent gain. Across the three lowest rates, mean percentage gains were $6.2\times$ as large in DINO, the selection metric, as in CLIP.\par\endgroup

\begingroup\clubpenalty=10000 \textbf{E6: Localizing delivered errors (DINO-defined), and what to ship.} On DINOv2 patch tokens (target: top-decile per-patch \emph{delivered} error, all $867$ images): the sender's \emph{direct-error map} (one decode) localizes the top-decile patches almost perfectly (AUROC $0.989/0.987$ at $0.0039/0.0312$\,bpp); the orbit map $U$ (mean pairwise cosine distance between corresponding DINOv2 tokens across five aligned reconstructions) reaches $0.637/0.749$, above the chance-level texture baseline ($0.513/0.509$). Recommendation (new here, tested setting): \emph{ship the sender's quantized direct-error map as side information}. Serialized ($16{\times}16{\times}4$\,bit $+$ range: $132$\,B $=$ $0.0040$\,bpp at $512^2$, $12.9\,\%$ of the $0.0312$-bpp payload; $260$\,B total with the $128$-B entry payload), it keeps AUROC $0.986/0.985$. The 132-byte map lets the receiver locate regions with large DINO errors without access to the original image.

\endgroup
\begin{table}[t]
\centering
\caption{Post-lock exploratory benchmark: judges vs.\ the panel consensus ($400$ pairs; panel harm $64.2\,\%$, pooled chance-corrected agreement $0.24$; dashes: score-only or label-only judges; DINOv2 AUROC uses continuous error, and $\tau$-rule $\kappa$ is averaged over splits).}
\label{tab:judges}
\scriptsize
\setlength{\tabcolsep}{4pt}
\renewcommand{\arraystretch}{0.94}
\begin{tabular}{lcc}
\toprule
judge & AUROC & $\kappa$ vs.\ consensus \\
\midrule
DINOv2 delivered error & $0.51$ & $-0.01$ \\
$e_0$ (the paper's routing score) & $0.52$ & -- \\
orbit $\widehat S_K$ & $0.59$ & -- \\
SigLIP2~\cite{siglip2025} & $0.63$ & -- \\
DreamSim~\cite{dreamsim2023} & $0.66$ & -- \\
Gemma-4-31B (best open VLM tested) & $0.70$ & $0.31$ \\
GPT-5.6 Sol (closed API, high reasoning) & $0.71$ & $0.42$ \\
first author (excluded from panel) & -- & $0.32$ \\
panel raters (each vs.\ consensus) & -- & $0.51$--$0.69$ \\
\bottomrule
\end{tabular}
\end{table}

\textbf{E7: Human adjudication. The certificate survives; the metric does not.} Three hypothesis-blind raters judged all $400$ delivered pairs at $0.0156$\,bpp under a pre-registered protocol\looseness=-1{} (rubric, order, analysis pre-committed by hash; informed consent; catch $0.75$--$1.0$, retest $0.75$--$0.80$; loss $=\mathbf{1}\{$altered or undecidable$\}$, majority, ties as harm). The panel judged 257 of the 400 reconstructions ($64.2\,\%$) content-altered (per-rater $44.0$--$77.5\,\%$), $3.3\times$ the $\tau$-threshold rate on the same pairs ($19.6\,\%$, split mean): the metric inherits the codec's false certainty. Thm.~\ref{thm:crc} applies verbatim: recalibrated on the panel loss, the $e_0$-routed tier ships $1.8/7.2/14.7\%$ at $\alpha{=}0.02/0.05/0.10$ with marginal risk $0.014/0.042/0.090$. Per-split exceedances: $7/13/11$ of $40$; bootstrap risk CI $[0.040,0.053]$ at $\alpha{=}0.05$: exceedances expected at expectation level, as pre-registered. Only two pairs showed a scene-level change by majority vote ($0.5\,\%$). The rubric also counts local substitutions, such as altered lettering. The sole mobile rater was the strictest. The score $e_0$ barely distinguishes panel-judged harm (AUROC $0.52$, Table~\ref{tab:judges}). The low shipment rate keeps marginal harm small. Human-aligned scores allow the tier to ship ${\sim}1.5\times$ as many under the same certificate.

\textbf{Limitations.} Under exchangeability, the bound controls the expected rate of harmful generative shipments for the loss used in calibration. Our human-loss calibration used three raters at one CoD-Lite tier under JPEG-90 postprocessing.

\clearpage
\IEEEtriggeratref{23}

\clearpage
\newcommand{\E}{\mathbb{E}}
\newcommand{\ind}{\mathbf{1}}
\twocolumn[{\centering
  \hypertarget{proofs}{}\pdfbookmark[1]{Supplementary Material}{supplement}
  {\Large Supplementary Material\par}\vspace{5pt}
  {\itshape False Certainty in Generative Image Compression: Rate-Distortion-Risk and Certified Deployment\par}\vspace{10pt}}]
\setcounter{equation}{3}

\section*{Proof of Proposition 1: Orbit Quantile Bound}
Fix $x$ and write $Z_k=\dsem(\Cod(T_kx),\Cod(x))$ for the $K$
independent draws $T_k\sim\mu$. For $q=q_{1-\delta}(x)$,
the quantile definition gives $\Pr(Z_k<q)\le1-\delta$.
The orbit maximum falls below $q$ exactly when all draws do, so
\[
  \Pr\{\widehat S_K(x)<q\}=\prod_{k=1}^K\Pr(Z_k<q)
  \le (1-\delta)^K.
\]

\section*{Proof of Theorem 1: Single-Tier Risk Control}
Let $N=n+1$ and let $X_1,\ldots,X_n,X_N$ be exchangeable.
The measurable score $s:\mathcal X\to\mathbb R$ and loss
$\ell:\mathcal X\to[0,1]$ are fixed independently of these images.
If an independent design set determines them, condition on that set.

Write $L_i(\lambda)=\ell(X_i)\ind\{s(X_i)\le\lambda\}$ and
$S_j^{-}=\{s(X_1),\ldots,s(X_j)\}\cup\{-\infty\}$.
For $\alpha\in[0,1]$, let $\hat\lambda$ be the largest
$\lambda\in S_n^{-}$ satisfying rule~(2) of the letter,
\begin{equation}
  \sum_{i=1}^{n}L_i(\lambda)+1\le N\alpha.
  \label{eq:calibration}
\end{equation}
An empty feasible set gives $\hat\lambda=-\infty$ and zero test
loss. Equal scores enter together under $s(X_i)\le\lambda$.

On the pooled sample, including the test image $X_N$, define
\begin{equation}
  \lambda_*=\max\left\{\lambda\in S_N^{-}:
    \sum_{i=1}^{N}L_i(\lambda)\le N\alpha\right\}.
  \label{eq:pooled}
\end{equation}
This finite set admits $-\infty$ since $L_i(-\infty)=0$. For a
feasible calibration threshold, $L_N(\hat\lambda)\le1$ gives
\[
  \sum_{i=1}^{N}L_i(\hat\lambda)
  \le \sum_{i=1}^{n}L_i(\hat\lambda)+1 \le N\alpha.
\]
Thus $\hat\lambda$ is feasible in~\eqref{eq:pooled} and
$\hat\lambda\le\lambda_*$ since $S_n^{-}\subseteq S_N^{-}$.
The same ordering holds for $\hat\lambda=-\infty$.

Permuting the images leaves $\lambda_*$ unchanged, so
$L_1(\lambda_*),\ldots,L_N(\lambda_*)$ are exchangeable.
By monotonicity,
\begin{equation}
  \E L_N(\hat\lambda)
  \le \E L_N(\lambda_*)
  =\E\!\left[\frac{1}{N}\sum_{i=1}^{N}L_i(\lambda_*)\right]
  \le\alpha,
  \label{eq:single-risk}
\end{equation}
by~\eqref{eq:pooled}, averaging over calibration and test images.

\newpage
\section*{Proof of Theorem 2: Tiered Routing}
Let $\Cod_m(x)$ be the reconstruction at tier $m\in\{1,\ldots,M\}$,
in order of increasing rate. At each tier, the score $s_m$ and loss
$\ell_m:\mathcal X\to[0,1]$ satisfy the assumptions of Theorem~1. In the letter, the default score
and the delivered DINO loss are
\begin{align*}
  s_m(x)&=\dsem(x,\Cod_m(x)),\\
  \ell_m(x)&=\ind\{\dsem(x,P(\Cod_m(x)))>\tau\},
\end{align*}
where $P$ is the post-decoding operation and $\tau$ is fixed on
the design set.

Calibrate each tier on the same $n$ images using~\eqref{eq:calibration}
at level $\alpha/M$ with
$L_i^{(m)}(\lambda)=\ell_m(X_i)\ind\{s_m(X_i)\le\lambda\}$.
Denote the resulting threshold by $\hat\lambda^{(m)}$ and let
$B_m=\{s_m(X_N)\le\hat\lambda^{(m)}\}$ be the event that the test
image meets tier $m$'s threshold. The policy ships at the first
accepting tier. Its shipment event at tier $m$ is therefore
\begin{equation}
  A_m=B_m\cap\bigcap_{j<m} B_j^{\,c}\ \subseteq\ B_m.
  \label{eq:shipment}
\end{equation}
Because $\ell_m\ge0$, this inclusion bounds the loss from actual
shipments by the loss that tier $m$ would incur on its own.
Applying~\eqref{eq:single-risk} to that tier gives
\begin{equation}
  \E[\ell_m(X_N)\ind\{A_m\}]
  \le \E[\ell_m(X_N)\ind\{B_m\}]
  \le \alpha/M.
  \label{eq:tier-risk}
\end{equation}
Summing~\eqref{eq:tier-risk} over the disjoint shipment events yields
the marginal generative risk bound
\begin{equation}
  R_{\mathrm{gen}}
  =\sum_{m=1}^{M}\E[\ell_m(X_N)\ind\{A_m\}]
  \le \alpha.
  \label{eq:generative-risk}
\end{equation}
The thresholds may be dependent because they share calibration
data. Each expectation above is over the full calibration and
test sample, so the argument also allows earlier tiers to select
which images reach later tiers.

\emph{Scope.} For a binary loss, $R_{\mathrm{gen}}$ is the
probability of a harmful generative shipment. Among generative
shipments the harm probability is $R_{\mathrm{gen}}/\Pr(\bigcup_m A_m)$
when the denominator is positive. If all
tiers reject, the fallback ships on
$A_{\mathrm{fb}}=\bigcap_{m=1}^{M}B_m^{\,c}$. Its loss contributes
an additional term to the delivered risk,
\[
  R_{\mathrm{delivered}}
  =R_{\mathrm{gen}}+\E[\ell_{\mathrm{fb}}(X_N)\ind\{A_{\mathrm{fb}}\}].
\]
Controlling this term requires a separate bound on the fallback.

\hypertarget{credits}{}\section*{Photo Credits for Fig.~\ref{fig:strip}}
The crops, reconstructions, and enlarged details are adapted from
two photographs in COCO val2017, both licensed under
\href{https://creativecommons.org/licenses/by/2.0/}{CC BY 2.0}.

\noindent\emph{Top row.} \href{https://www.flickr.com/photos/mistybushell/3591078425/}{``Maria Sharapova and her shadow''} by Misty (sub\_lime79).

\noindent\emph{Bottom row.} \href{https://www.flickr.com/photos/thomasrdororg/8286443047/}{``Josie giving her teddy bears toilet training lessons. This would not bother me if she was actually toilet trained.''} by Tom Reynolds (thomasrdotorg).

\end{document}